\documentclass[conference]{IEEEtran}
\IEEEoverridecommandlockouts
\usepackage{graphicx,booktabs,amsmath,amssymb,xcolor,url,tikz}
\usetikzlibrary{positioning,calc,arrows.meta}

\title{\LARGE \bf Depth-Only Adaptation of a Pretrained\\
Vision-Language-Action Model via Paired RGB--Depth Images}
\author{Yechan Seo$^{1,2}$, Jae Hun Hwang$^{1,3}$, and Hong-In Won$^{1,4,*}$%
\thanks{$^{1}$Manufacturing AI Research Center, Korea Institute of Industrial Technology (KITECH), Incheon 21999, Republic of Korea.}%
\thanks{$^{2}$Department of Intelligent Robotics, Sungkyunkwan University, Suwon, Republic of Korea.}%
\thanks{$^{3}$Department of Artificial Intelligence Convergence, Hanyang University, Seoul, Republic of Korea.}%
\thanks{$^{4}$HYU-KITECH Joint Department, Graduate School, Hanyang University, Seoul, Republic of Korea.}%
\thanks{$^{*}$Corresponding author: Hong-In Won.}%
\thanks{{\tt\footnotesize \{seok363, jv29734v, luvhayym\}@kitech.re.kr}}}
\begin{document}
\maketitle
\thispagestyle{empty}\pagestyle{empty}
\begin{abstract}
Can a robot policy trained on color images perform the same tasks using depth images alone? We use paired color (RGB) and depth images to adapt the visual encoder of $\pi_{0.5}$, a vision-language-action model already trained on the LIBERO tasks. For each patch of a depth image, the new encoder learns to reproduce the feature vector that the original encoder assigns to the corresponding color patch. This training uses no action labels and leaves the language and action components unchanged. In 2{,}000 matched simulation trials, the success rates are 96.3\% for depth alone and 96.2\% for RGB. With image pairs from one demonstration per task, success averages 95.1\% across five demonstration subsets. On LIBERO-Plus, changing the camera viewpoint produces the largest gap: the depth policy trails RGB by 8.3 percentage points. Under strong synthetic depth noise, adding noise during training raises success from 38.0\% to 78.1\%.
\end{abstract}

\section{Introduction}
Vision-language-action (VLA) models such as $\pi_0$ and $\pi_{0.5}$~\cite{pi0,pi05} use color (RGB) images to guide a robot's actions. Their visual encoders draw on large-scale image--text pretraining~\cite{brohan2023rt2,kim2024openvla}. In a dim warehouse or factory, however, an RGB camera may capture little of the scene. An image-only policy had a 0\% success rate on a pick-and-place task at 20\,lux~\cite{zhai2026evla}. In a temperature-based bottle task, the Safe-Night VLA baseline with color and depth inputs and its safety filter disabled succeeded in 10\% of trials in dim light and 24\% in normal light~\cite{yu2026safenight}. Active stereo cameras project their own infrared pattern to measure depth even in darkness~\cite{keselman2017realsense,intel2019d400}. Can depth replace RGB in a policy that has already learned the task?

Most VLAs that use depth images or point clouds combine them with RGB~\cite{yuan2025depthvla,li2025qdepthvla,sun2025geovla,li2025pointvla,qu2025spatialvla}. Other approaches train policies directly on three-dimensional observations, either for specific tasks or across tasks~\cite{ze2024dp3,ze2024idp3,yang2025fp3}. We change what the robot sees by adapting just the image encoder of a pretrained RGB policy.

The encoder represents each image patch by a feature vector, or \emph{token}. We copy the SigLIP image encoder~\cite{zhai2023siglip} of $\pi_{0.5}$ and train the copy to produce the same tokens from a depth image as the original encoder produces from the paired RGB image. This extends supervision transfer~\cite{gupta2016cross} to the tokens that connect vision to language and action in a VLA. The original encoder supplies the training targets. The paired views can be recorded while RGB is available. At test time, the depth encoder supplies all visual tokens.

We examine three questions:
\begin{itemize}
\item How closely do depth tokens match RGB tokens, and how much of the original task performance does the robot retain?
\item With one demonstration per task, how does matching tokens compare with training on action labels from the same demonstrations?
\item How do changes in viewpoint, scene layout and sensing conditions affect the adapted policy, and how much does training with noisy depth images help?
\end{itemize}
We address these questions in simulation on LIBERO, LIBERO-Plus and LIBERO-PRO, with additional tests of depth noise and illumination.

\section{Related Work}
\textbf{Depth as a complement to color.} Some VLAs use depth or point clouds to guide visual processing or action generation~\cite{bhat2025cavla,sun2025geovla,li2025pointvla}. Others predict depth as an auxiliary task~\cite{yuan2025depthvla,li2025qdepthvla} or estimate depth from RGB to encode three-dimensional positions~\cite{qu2025spatialvla}. The closest approach, SeeR-VLA~\cite{lee2026seer}, initializes a pointmap encoder from the RGB encoder of $\pi_{0.5}$~\cite{pi05}. It adds the resulting features to the RGB tokens. Our encoder supplies all visual tokens from depth alone.

Spatial Forcing~\cite{li2025spatialforcing} and GLaD~\cite{guo2025glad} train RGB encoders to match representations from fixed 3D models. GeoBridge-VLA~\cite{song2026geobridge} and SPARK-VLA~\cite{park2026spark} also use geometric supervision during training and retain RGB at inference. Depth Helps~\cite{pang2024depthhelps} adds depth to a pretrained RGB policy during training on LIBERO and deploys it with RGB.

A related line of work changes the tokens supplied to a fixed policy. RayWrist~\cite{baek2026raywrist} fills in missing wrist-camera tokens, and SPECTRA-VLA~\cite{hsu2026spectra} adds hyperspectral residuals to the visual tokens. THING~\cite{syed2026thing} uses touch to estimate object shape and pose, then renders visual tokens. We learn the mapping from depth to visual tokens directly from paired images.

\textbf{Policies that use point clouds alone.} These include diffusion policies trained per task~\cite{ze2024dp3,ze2024idp3}, a pretrained 3D policy~\cite{yang2025fp3} and policies that reuse 2D image encoders~\cite{jia2025lift3d}. Our starting point is a VLA that already performs the tasks from two RGB views.

\textbf{Transferring representations between sensors.} Supervision transfer~\cite{gupta2016cross} trains a depth network to predict features of a fixed RGB network from paired, unlabeled images. The authors compare this approach with copying the RGB weights. FitNets~\cite{romero2015fitnets} matches intermediate feature maps, and modality hallucination~\cite{hoffman2016hallucination} predicts depth-like features from RGB. ModDrop~\cite{neverova2016moddrop} and Omnivore~\cite{girdhar2022omnivore} train a single model to handle missing or different inputs.

ImageBind~\cite{girdhar2023imagebind} and LanguageBind~\cite{zhu2024languagebind} map sensor inputs into pretrained image or language embedding spaces. Vanishing Depth~\cite{koch2025vanishing} adds a depth adapter to pretrained RGB encoders. GEP~\cite{cao2026gep} uses regression and contrastive learning to align an event encoder with a fixed vision model. Our targets are the SigLIP~\cite{zhai2023siglip} patch tokens that the PaliGemma~\cite{beyer2024paligemma} backbone of the robot policy receives.

\textbf{Robustness to changes in lighting and scene layout.} LIBERO-Plus~\cite{fei2025liberoplus} and LIBERO-PRO~\cite{zhou2025liberopro} show that policies with near-perfect success on LIBERO~\cite{liu2023libero} can struggle when the camera, lighting, objects or instructions change. LIBERO-Plus reports near-total failure when the cameras are blacked out.

Safe-Night VLA~\cite{yu2026safenight} supplements RGB with thermal and color-coded depth images. E-VLA~\cite{zhai2026evla} and Event-VLA~\cite{liu2026eventvla} incorporate event cameras. RawVLA~\cite{liu2026rawvla} uses a neural image processor to convert raw sensor measurements into images for a fixed VLA. CoRE-VLA~\cite{zhang2026core} learns to select among available sensors by dropping inputs during training. \emph{Lights, Camera, Malfunction}~\cite{watanabe2026lights} reports that policies robust to lighting changes, including $\pi_{0.5}$, can still overlook color cues. We evaluate what the policy retains when depth replaces both RGB views.

\section{Method}\label{sec:method}
\begin{figure*}[t]\centering
\resizebox{\textwidth}{!}{\begin{tikzpicture}[x=1mm,y=1mm,font=\footnotesize,>=Stealth,
  tok/.style={draw=black!70,line width=.3pt,minimum width=2.6mm,minimum height=2.6mm,inner sep=0pt},
  lab/.style={font=\scriptsize,align=center},
  hdr/.style={font=\bfseries\small,anchor=west},
  box/.style={draw=black!70,thick,rounded corners=2pt,align=center}]
\def\layerstack#1#2#3#4#5{\foreach \i in {1,...,#3}{%
  \pgfmathsetmacro\xx{#1+(\i-1)*2.4}%
  \filldraw[fill=#5!35,draw=black!65,line width=.3pt] (\xx,#2) -- ++(1.6,2.2) -- ++(0,#4) -- ++(-1.6,-2.2) -- cycle;}}
\def\tokrow#1#2#3#4#5{\foreach \k in {1,...,#3}{\node[tok,fill=#4] (#5\k) at (#1+\k*3.1,#2) {};}%
  \node[font=\scriptsize] (#5e) at (#1+#3*3.1+3.6,#2) {$\cdots$};}
\node[hdr] at (-2,27) {(a) Action-label-free token alignment (M0)};
\node[inner sep=0pt,draw=black!60] (irgb) at (8,13) {\includegraphics[width=15mm]{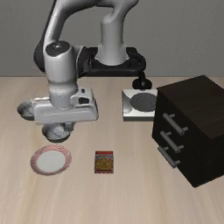}};
\node[inner sep=0pt,draw=black!60] (idep) at (8,-9) {\includegraphics[width=15mm]{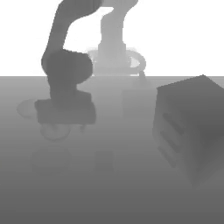}};
\node[lab,above=0.6mm of irgb] {RGB render};
\node[lab,below=0.6mm of idep] {depth render};
\foreach \r/\c/\y in {irgb/blue!25/13, idep/orange!30/-9}{
  \foreach \a in {0,...,3}{\foreach \b in {0,...,3}{\draw[fill=\c,draw=black!55,line width=.25pt] (20+\a*1.7,\y-3.4+\b*1.7) rectangle ++(1.7,1.7);}}}
\draw[->] (irgb.east) -- (19.5,13); \draw[->] (idep.east) -- (19.5,-9);
\node[lab] at (23.4,19.2) {patches};
\layerstack{31}{6.5}{9}{11}{gray}
\layerstack{31}{-15.5}{9}{11}{orange}
\draw[->] (27.4,13) -- (30.5,13); \draw[->] (27.4,-9) -- (30.5,-9);
\node[lab] at (43,22.5) {\textbf{teacher} $E_{\mathrm{rgb}}$: RGB image encoder, \textit{frozen}};
\node[lab] at (40,-25) {\textbf{student} $E_{\mathrm{d}}$: depth image encoder, \textit{trained}};
\draw[->,dashed,thick,orange!70!black] (43,5.6) -- node[right,lab,text=orange!60!black]{initialization\\from $E_{\mathrm{rgb}}$} (43,-2.6);
\draw[->] (54.5,13) -- (57.5,13); \draw[->] (54.5,-9) -- (57.5,-9);
\tokrow{55}{13}{6}{blue!30}{t}
\tokrow{55}{-9}{6}{orange!45}{s}
\node[lab] at (68,17.6) {teacher tokens $t_1,\dots,t_{256}$};
\node[lab] at (68,-13.6) {student tokens $s_1,\dots,s_{256}$};
\node[box,fill=green!10,minimum height=11mm] (loss) at (103,2) {token-level alignment loss\\[1mm]$\displaystyle \mathcal{L}=\mathcal{L}_{\cos}+\mathcal{L}_{\mathrm{NMSE}}$\\[1mm]{\scriptsize batch aggregation: Eq.~(1)}};
\draw[->] (te.east) -- node[above,lab,pos=.45]{stop-grad} (loss.north west);
\draw[->] (se.east) -- (loss.south west);
\draw[->,thick,red!70!black,dashed] (loss.south) |- node[pos=.7,below,lab,text=red!60!black]{gradient updates $E_{\mathrm{d}}$ only} (51.5,-21) -- (51.5,-15.8);
\node[box,draw=black!40,fill=black!3,text width=44mm,font=\scriptsize,align=left] at (147,2) {%
  \textbf{Training data:} paired RGB--depth renders of the training scenes (front and wrist cameras), as few as one demonstration's frames per task.\\[0.6mm]
  \textbf{No action labels} are used; the language model and action expert remain frozen.};
\begin{scope}[yshift=-60mm]
\node[hdr] at (-2,27) {(b) Depth-only inference: $E_{\mathrm{d}}$ in place of $E_{\mathrm{rgb}}$, frozen downstream components};
\node[inner sep=0pt,draw=black!60] (df) at (8,13) {\includegraphics[width=15mm]{figs/arch_depth_front.png}};
\node[inner sep=0pt,draw=black!60] (dw) at (8,-7) {\includegraphics[width=15mm]{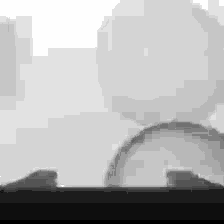}};
\node[lab,above=0.6mm of df] {front depth};
\node[lab,below=0.6mm of dw] {wrist depth};
\layerstack{20}{-3.5}{9}{17}{orange}
\node[lab] at (31,19.5) {$E_{\mathrm{d}}$ (from (a))};
\draw[->] (df.east) -- (19.5,13); \draw[->] (dw.east) -- (19.5,-7);
\tokrow{43}{13}{4}{orange!45}{f}
\tokrow{43}{7.5}{4}{orange!45}{w}
\tokrow{43}{2}{4}{green!35}{x}
\draw[->] (42,13) -- (44.6,13); \draw[->] (42,7.5) -- (44.6,7.5);
\node[lab,anchor=west] at (63.5,13) {front image tokens (256)};
\node[lab,anchor=west] at (63.5,7.5) {wrist image tokens (256)};
\node[lab,anchor=west] at (63.5,2) {instruction tokens};
\node[lab,anchor=west,text width=40mm,align=left,font=\scriptsize\itshape] at (44,-10) {``pick up the black bowl \dots\ and place it on the plate''};
\draw[->,thick] (91,5) -- (96.5,5);
\layerstack{97}{-8}{10}{24}{gray}
\node[lab] at (110,21.5) {vision-language backbone\\\textit{unchanged}};
\draw[->,thick] (122.5,5) -- node[above,lab]{KV} (127.5,5);
\layerstack{128}{-8}{6}{24}{gray}
\node[lab] at (135,21.5) {action expert\\\textit{unchanged}};
\foreach \k in {1,...,4}{\node[tok,fill=white,dashed] at (127+\k*3.1,-20) {};}
\node[lab,anchor=east] at (128.6,-20) {noisy actions $A^{\tau}$};
\draw[->] (134.8,-18.2) -- (134.8,-8.6);
\draw[->,thick] (143.5,5) -- (148,5);
\foreach \k in {1,...,5}{\node[tok,fill=red!35] at (146.5+\k*3.1,5) {};}
\node[lab] at (155.8,10.2) {predicted action chunk $A_t$};
\node[lab] at (155.8,0.3) {$a_{t},\dots,a_{t+H-1}$};
\draw[->,red!60!black] (164.5,5) -- (172,5) node[above,lab,pos=.5]{robot};
\draw[->,red!60!black,rounded corners=2pt] (155.8,-1.8) -- (155.8,-14) -- (141.2,-14) -- (141.2,-8.3);
\node[lab,text=red!60!black,anchor=north] at (156,-14.6) {flow matching,\\10 denoising steps};
\draw[dashed,thick,rounded corners=3pt,orange!70!black] (18,-27.5) rectangle (175,24.6);
\node[lab,text=orange!60!black,anchor=south east] at (174.5,-27.1) {M1 (optional): full-policy fine-tuning with depth demonstrations};
\end{scope}
\node[tok,fill=gray!35] at (126,27) {}; \node[lab,anchor=west] at (128,27) {frozen};
\node[tok,fill=orange!35] at (140,27) {}; \node[lab,anchor=west] at (142,27) {trained};
\node[tok,fill=red!35] at (156,27) {}; \node[lab,anchor=west] at (158,27) {actions};
\end{tikzpicture}}
\caption{Adapting the image encoder. (a) The depth encoder (student) starts with the weights of the fixed RGB encoder (teacher). It learns to match the teacher's tokens for the same view, using paired images without action labels. (b) At test time the depth encoder supplies tokens from both cameras. The language model and action expert use these tokens to produce a sequence of actions (M0). Contrast is enhanced in the wrist image for display.}
\label{fig:method}
\end{figure*}

\textbf{Visual input.} The robot observes the scene from a front camera and a wrist camera (Fig.~\ref{fig:method}). In $\pi_{0.5}$~\cite{pi05}, the SigLIP encoder $E_{\mathrm{rgb}}$~\cite{zhai2023siglip} converts each view into 256 patch tokens. Its 414.8 million parameters include a projection that maps each token to the 2{,}048 dimensions expected by the language model. We replace both color images with metric depth images and keep the PaliGemma language model~\cite{beyer2024paligemma} and the module that generates actions by flow matching (the action expert)~\cite{pi0,pi05} fixed during alignment.

\textbf{Depth input.} We clip depth $z$ to $[0,2]$\,m, map this interval linearly to $[0,255]$ and assign zero to invalid pixels. Alignment uses unrounded values. At test time we round to 8 bits, giving a depth increment of 7.8\,mm. For comparison, the RealSense D435i reports 16-bit depth with a default unit of 1\,mm~\cite{keselman2017realsense,intel2019d400}. We replicate the depth image across three channels, then resize and pad it to $224\times224$ pixels as for RGB.

\textbf{Token alignment (M0).} We initialize a single depth encoder $E_{\mathrm{d}}$ for both cameras by copying $E_{\mathrm{rgb}}$ from the released \texttt{pi05\_libero} checkpoint. Each training pair $(x_{\mathrm{rgb}}, x_{\mathrm{d}})$ shows the same scene from the same camera. For pair $b$ in batch $\mathcal{B}$, the depth encoder predicts $s_b = E_{\mathrm{d}}(x_{\mathrm{d}})$ and the fixed RGB encoder supplies the target $t_b = E_{\mathrm{rgb}}(x_{\mathrm{rgb}})$. Each matrix has $256\times2048$ entries, with row $i$ denoted by $s_{b,i}$ or $t_{b,i}$.

The first loss term matches token directions by averaging cosine distance over patches and images. The second also accounts for token magnitude. It divides the total squared error by the total squared norm of the RGB targets in the batch, where $\lVert\cdot\rVert_F$ denotes the Frobenius norm:
\begin{equation}
\mathcal{L} = \frac{1}{256|\mathcal{B}|}\sum_{b\in\mathcal{B}}\sum_{i=1}^{256}\bigl(1-\cos(s_{b,i}, t_{b,i})\bigr) + \frac{\sum_{b}\lVert s_b - t_b\rVert_F^2}{\sum_{b}\lVert t_b\rVert_F^2}.
\end{equation}

\textbf{Training pairs.} We render LIBERO demonstrations~\cite{liu2023libero} with a depth buffer. For each task, demonstrations 0--44 form the training set and 45--49 the validation set. Excluding four corrupted renders leaves 1{,}799 training and 197 validation demonstrations. Each time we load a training demonstration, we draw eight time steps at random from the full sequence. The two cameras provide 16 image pairs per draw.

\textbf{Training schedule.} We train the encoder for 30{,}000 steps with 32 image pairs per batch using AdamW~\cite{loshchilov2019adamw}, weight decay $10^{-4}$ and gradient clipping at 1.0. The learning rate rises to $10^{-5}$ over 500 steps and then follows a cosine schedule to 10\% of its peak. Training takes about 3 hours on one GPU. We use the final weights of each run, without an exponential moving average or selection by task success. Shorter runs in Sec.~\ref{sec:results} use the same schedule shape. At test time $E_{\mathrm{d}}$ replaces $E_{\mathrm{rgb}}$.

\textbf{Alignment with synthetic depth noise (M0-NA).} Depth sensors can miss readings at object boundaries and on reflective or textureless surfaces. Measurement noise also varies with distance~\cite{keselman2017realsense,ahn2019d435}. We simulate four effects of a D435i-like sensor in sequence. First, we add noise along the viewing axis, $z + \mathcal{N}(0, (c z^2)^2)$~\cite{ahn2019d435}. Second, we remove a fraction $p_{\mathrm{edge}}$ of depth-edge pixels. We identify an edge where the magnitude of the central-difference gradient of clean depth divided by depth exceeds 0.05 per pixel. Third, we invalidate each cell of a 16-pixel grid with probability $f$. Fourth, we discard readings below the minimum range $z_{\min}$. We quantize the result to 1\,mm and set invalid pixels to zero.

The mid setting uses $c{=}0.005$\,m$^{-1}$, $p_{\mathrm{edge}}{=}0.3$ and $f{=}1\%$, with no minimum range. The strong setting uses $c{=}0.015$\,m$^{-1}$, $p_{\mathrm{edge}}{=}0.8$ with one-pixel dilation, $f{=}4\%$ and $z_{\min}{=}0.17$\,m. For each training image we choose clean, mid or strong depth with equal probability and keep the RGB target unchanged. Training and evaluation use independently seeded noise generators. This variant uses the same image pairs and inference procedure as standard alignment.

\textbf{Fine-tuning after alignment (M1).} We also fine-tune the full policy with the aligned encoder on depth demonstrations. The schedule uses 15{,}000 steps with batches of 32, compared with 30{,}000 steps and batches of 256 for the released checkpoint. The starting weights of the encoder distinguish this variant from direct fine-tuning on depth (B3).

\section{Experimental Setup}\label{sec:setup}
\textbf{Paired trials.} We evaluate four LIBERO suites~\cite{liu2023libero}: Spatial, Object, Goal and Long. Each suite has 10 tasks, each with 50 official initial states, for 2{,}000 episodes per policy. In the openpi evaluation loop~\cite{openpi}, the VLA predicts a sequence of 10 actions using 10 flow-matching denoising steps. The robot executes the first five actions before replanning.

We pair trials by task and initial state and use the same evaluation settings for both policies. The exact McNemar test~\cite{mcnemar1947} compares the two counts of discordant pairs: episodes in which the first policy alone succeeds and those in which the second alone succeeds. We report $p$-values without adjustment for multiple comparisons and paired 95\% confidence intervals (CIs) using Newcombe's score method for paired proportions (method~10)~\cite{newcombe1998}. These comparisons concern fixed checkpoints. Across training runs, the standard deviation (SD) reflects variation in both the selected demonstrations and the training seed, which changes with each subset. Table~\ref{tab:s1} uses a separate set of evaluations with common settings across checkpoints. We compute statistics and differences from unrounded values and report differences in success rates in percentage points.

\textbf{Visual inputs.} The RGB reference (R) is the released \texttt{pi05\_libero} policy. Three controls keep its encoder fixed and replace both camera images with black images (B1), raw depth (B2) or depth mapped to color with the JET palette (B2-jet)~\cite{eitel2015multimodal}. The two aligned encoders learn from clean depth (M0) or a mixture of clean and noisy depth (M0-NA).

\textbf{Training on action labels.} We fine-tune either the full RGB policy on depth demonstrations (B3) or just its image encoder (B3-enc). A third policy (M1) starts from the aligned depth encoder and uses the same full-model training as B3. All three follow a shortened openpi schedule: 15{,}000 steps, batches of 32, AdamW with gradient clipping at 1.0 and an exponential moving average of the weights with decay 0.999. The learning rate peaks at $2.5{\times}10^{-5}$ after 1{,}000 warm-up steps and decays to $2.5{\times}10^{-6}$ along a cosine curve.

\textbf{Point-cloud policy.} We train a 3D diffusion policy (B5) from scratch on the same demonstrations. Our implementation follows 3D Diffusion Policy (DP3)~\cite{ze2024dp3}. It uses a point encoder, a conditional one-dimensional U-Net~\cite{chi2023diffusion} and a denoising diffusion implicit sampler~\cite{song2021ddim}. A single policy handles all 40 tasks using the robot state and a learned embedding of the task index in place of language. We sample 1{,}024 points uniformly from valid front-camera readings within 1.6\,m. Training uses all frames of the 1{,}799 demonstrations for 60{,}000 steps with AdamW, a learning rate of $10^{-4}$ and batches of 256. The policy predicts 16 actions and executes the first five before replanning.

\textbf{Changes to the task and scene.} We test each of 8{,}429 LIBERO-Plus~\cite{fei2025liberoplus} cases once across six families: background texture, lighting, object layout, camera viewpoint, language instruction and initial robot state. We omit the benchmark's sensor-noise family because it alters RGB alone. LIBERO-PRO~\cite{zhou2025liberopro} replaces objects or changes their appearance. We run 50 trials per task.

\textbf{Depth noise.} We apply the mid or strong noise model of Sec.~\ref{sec:method} to both cameras. The two aligned policies receive the same noise parameters and random seeds at each episode and time step.

\textbf{Illumination.} We scale all scene lights by $s\in\{1,0.3,0.1,0.03,0.01,0\}$. The simulated RGB camera applies automatic gain up to $16\times$ with shot and read noise~\cite{foi2008noise}. Active stereo cameras such as the D435i project their own infrared pattern in darkness~\cite{keselman2017realsense}. In our simulation, depth comes from the renderer's depth buffer and is independent of scene lighting. We add mid-level depth noise at both tested illumination levels.

\section{Results}\label{sec:results}
\begin{table*}[t]\centering\caption{Success on LIBERO (\%). Each policy runs 50 trials on each of 40 tasks. The last column compares each policy with the RGB reference (R) using the exact McNemar test.}\label{tab:main}
\begin{tabular}{lccccc|c}
\toprule
Policy & Spatial & Object & Goal & Long & Avg & $p$ vs R \\
\midrule
R (RGB $\pi_{0.5}$) & 97.6 & 98.6 & 97.8 & 90.6 & 96.2 & -- \\
B1 (black image) & 0.0 & 0.0 & 0.4 & 0.0 & 0.1 & $<10^{-4}$ \\
B2 (raw depth, RGB encoder) & 63.0 & 85.8 & 60.4 & 37.2 & 61.6 & $<10^{-4}$ \\
B2-jet (JET colormap, RGB encoder) & 0.8 & 22.2 & 20.4 & 4.4 & 12.0 & $<10^{-4}$ \\
B3 (depth fine-tune) & 96.2 & 99.6 & 97.2 & 94.0 & 96.8 & 0.3 \\
M0 (align only) & 98.6 & 97.8 & 96.4 & 92.2 & 96.3 & 0.93 \\
M1 (M0 + fine-tune) & 96.8 & 98.8 & 95.8 & 93.0 & 96.1 & 1 \\
\bottomrule
\end{tabular}
\end{table*}

\textbf{Switching from RGB to depth.} The aligned depth policy completes 1{,}925 of 2{,}000 trials (96.3\%) and the original RGB policy completes 1{,}923 (96.2\%; Table~\ref{tab:main}). The paired difference is $+0.1$ percentage points (95\% CI $[-1.0,+1.2]$; $p{=}0.93$). Full-model fine-tuning yields 96.8\% when starting from the RGB encoder and 96.1\% when starting from the aligned encoder ($p{=}0.86$ for the latter versus alignment alone).

Changing the input alone gives a different result. With the original RGB encoder, success is 61.6\% on raw depth, 12.0\% on color-coded depth and 0.1\% on black images. The RGB policy succeeds in 719 trials where the raw-depth control fails. The reverse occurs in 28 trials. For color-coded depth the corresponding counts are 1{,}686 and 2.

In a separate run with 2{,}000 matched episodes, the aligned policy using front and wrist depth images achieves 96.5\%. The point-cloud policy trained from scratch on front views achieves 74.7\%, a gap of 21.8 points ($p{<}10^{-4}$). Its success rates are 79.2\% on Spatial, 92.6\% on Object, 82.6\% on Goal and 44.4\% on Long.

\begin{figure*}[t]\centering\includegraphics[width=\textwidth]{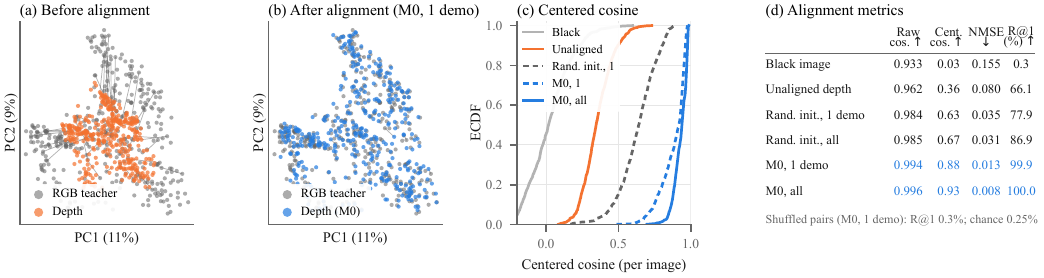}
\caption{Agreement between RGB and depth tokens on 788 held-out pairs (two frames from each of 197 demonstrations per camera). (a, b) Each point represents one front-camera image. Lines connect every eighth RGB--depth pair. Both panels use the same principal components (PC1 and PC2) fitted to the RGB calibration set. Percentages give the variance explained on that set. (c) Empirical cumulative distribution (ECDF) of centered cosine similarity across both cameras. (d) Mean scores across pairs. Raw and centered cosine measure token similarity before and after removing the mean RGB token. NMSE is normalized mean squared error. R@1 is the percentage of depth images whose top-ranked RGB match is the paired image. Single-demonstration results use subset~0.}\label{fig:token}\end{figure*}

\textbf{Image-specific agreement.} Even a black image gives a raw cosine similarity of 0.933 to RGB tokens (Fig.~\ref{fig:token}d). Much of the representation is shared across images. The mean RGB token at each patch position accounts for 95\% of token energy in the front view and 93\% in the wrist view. We compute this fraction on a fixed calibration subset of training demonstrations as $\|\bar{t}\|_F^2$ divided by the mean of $\|t\|_F^2$, where $t$ is the $256{\times}2048$ token matrix of an image.

To isolate what changes from image to image, we subtract the mean RGB token for each camera and patch position from both sets of tokens. We average raw and centered cosine similarities over the 256 patches in each image. We compute normalized mean squared error (NMSE) per image and then average over images.

We measure retrieval accuracy (recall at one, R@1) by asking how often the paired RGB image ranks first in centered similarity for a given depth image. The 393 candidates come from the same camera and exclude the other frame of the same demonstration. Ties count as failures. The 95\% bootstrap intervals over demonstrations extend at most $\pm0.002$ for raw cosine and NMSE, $\pm0.016$ for centered cosine and $\pm4.0$ points for retrieval.

With the original encoder, centered cosine similarity is 0.36 and retrieval accuracy is 66\%. Alignment with one demonstration per task raises these scores to 0.88 and 99.9\%; with all demonstrations they reach 0.93 and 100\%. Starting from random weights gives 0.63--0.67 and 78--87\%, respectively. Shuffling the pairs brings retrieval close to chance (0.25\%). With one demonstration per task, the wrist view has lower centered similarity than the front view (0.82 versus 0.95).

The projections in Fig.~\ref{fig:token}a,b illustrate how alignment brings the depth and RGB representations together. We flatten each centered token matrix and project it onto the first two principal components of the centered RGB calibration tokens. The shift in similarity extends across the distribution of images (Fig.~\ref{fig:token}c).

\begin{table}[t]\centering\caption{Rank correlation (Spearman's $\rho$) between token scores and task success. Each checkpoint uses 788 held-out pairs and 2{,}000 episodes. We reverse the sign of NMSE so that higher scores indicate closer agreement. Same-task retrieval compares the paired image with 2--8 alternatives from other demonstrations of that task (chance: 11.3\%).}\label{tab:s1}
\setlength{\tabcolsep}{3pt}\begin{tabular}{lcccccc}\toprule
Checkpoints & $n$ & Raw cos & Cent.\ cos & $-$NMSE & R@1 & Same-task R@1\\\midrule
All adapted & 42 & 0.77 & 0.71 & 0.63 & 0.69 & 0.77\\
RGB init & 33 & 0.52 & 0.41 & 0.39 & 0.35 & 0.51\\\bottomrule
\end{tabular}\end{table}

\textbf{Token agreement and task success.} We compare 42 checkpoints from repeated runs that vary encoder initialization, loss, training duration and frame selection. The rank correlation between centered cosine similarity and task success is 0.71 across all checkpoints and 0.41 among the 33 initialized from RGB weights (Table~\ref{tab:s1}). Resampling training configurations gives 95\% CIs of $[0.17,0.93]$ and $[-0.17,0.81]$, respectively. In an exploratory comparison excluding cosine-only training, the correlation is 0.67 for the remaining 28 RGB-initialized checkpoints.

The association weakens within the RGB-initialized group for all metrics. Raw cosine has a higher observed correlation than centered cosine in both groups. The two loss functions illustrate the difference between token agreement and task success. With cosine loss alone, centered similarity averages 0.77, compared with 0.89 for the combined loss. In the same evaluation block, the corresponding success rates across five demonstration subsets are 94.78\% and 94.75\%. We test five checkpoints per loss on the same 2{,}000 episodes.

\begin{figure}[t]\centering\includegraphics[width=\columnwidth]{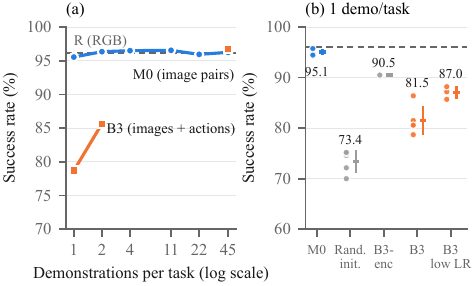}
\caption{LIBERO success with limited training data (2{,}000 trials per run). (a) Token alignment (M0) uses image pairs. Full-model fine-tuning (B3) also uses action labels. Both use subset~0. The horizontal axis is logarithmic. The dashed line marks the RGB policy. We test B3 at 1, 2 and 45 demonstrations per task. (b) One demonstration per task. Dots mark subsets, horizontal ticks the mean and vertical bars one standard deviation. Alignment, random initialization and B3 each use five subsets. B3 with a tenfold lower learning rate (low LR) uses three; encoder-only action training (B3-enc) uses one.}\label{fig:eff}\end{figure}

\textbf{One demonstration per task.} The RGB policy starts from a checkpoint trained on LIBERO. Figure~\ref{fig:eff} shows how much data it takes to switch its visual input to depth. One demonstration per task supplies 40 of the 1{,}799 training demonstrations (2.2\%). We resample both camera streams throughout training.

On subset~0 we can compare two ways of training the image encoder alone. This is the only subset tested with both objectives. Matching tokens gives 95.6\% success, compared with 90.5\% for training on action labels (B3-enc). The paired difference is 5.1 points (145 versus 44 discordant pairs, $p{=}8.6{\times}10^{-14}$). On Long the two policies achieve 88.2\% and 77.0\%, respectively.

Fine-tuning the full model on subset~0 at the reference learning rate yields 78.7\% overall and 60.2\% on Long. The advantage of alignment on this subset is 16.9 points (95\% CI $[15.0,18.8]$, $p{<}10^{-4}$). With two demonstrations per task, success reaches 96.4\% for alignment and 85.7\% for full-model fine-tuning ($p{<}10^{-4}$). With all demonstrations the rates are 96.3\% and 96.8\% ($p{=}0.40$). Across the tested settings from two to 45 demonstrations per task, alignment ranges from 96.0\% to 96.6\%.

\textbf{Variation across demonstration subsets.} Across five subsets with one demonstration per task, alignment averages $95.1\pm0.6$\% and full-model fine-tuning averages $81.5\pm2.9$\% (mean $\pm$ SD). Alignment scores higher on every subset (each $p{<}10^{-30}$; Fig.~\ref{fig:eff}b). For fine-tuning, success varies most across subsets on Object, where success ranges from 76.4\% to 93.0\%.

Reducing the peak learning rate tenfold to $2.5{\times}10^{-6}$ improves full-model fine-tuning on subsets 2--4. Success rises from 80.4, 80.6 and 86.4\% to 85.7, 87.2 and 88.2\%, respectively. On those same subsets, alignment averages $95.0\pm0.7$\% and fine-tuning at the lower rate averages $87.0\pm1.3$\%. The mean difference is 7.9 points, ranging from 7.3 to 9.0 points (each $p{<}10^{-17}$). The largest remaining gap is on Long, where fine-tuning scores 71.0\% on subset~2.

\textbf{Earlier fine-tuning checkpoints.} On subset~0, full-model fine-tuning reaches 82.2, 80.2 and 78.7\% after 5{,}000, 10{,}000 and 15{,}000 steps, respectively. Alignment reaches 95.6\% (each $p{<}10^{-4}$). On subset~1, fine-tuning reaches 86.3\% at 5{,}000 steps and 81.5\% at 15{,}000 steps. Alignment reaches 94.9\%, 8.6 points above the earlier checkpoint (231 versus 59 discordant pairs, $p{=}3.3{\times}10^{-25}$).

On subsets 2--4 the 5{,}000-step checkpoints score 85.4, 86.3 and 89.0\%, compared with 94.7, 94.5 and 95.8\% for alignment. On subset~3 the paired counts are 241 versus 77 ($p{=}8{\times}10^{-21}$).

\begin{table}[t]\centering\caption{Encoder initialization and training objective: LIBERO success (\%, 2{,}000 episodes per run). The label enc. denotes the image encoder. The one-demonstration column uses subsets 0--4 for B3, M0 and random initialization, 0--2 for cosine loss, 0--1 for normalized mean squared error (MSE) and subset~0 alone for B3-enc. Repeated runs give the mean $\pm$ SD. $^\dagger$Subsets 2--4; the reference learning rate (LR) gives $82.5 \pm 3.4$\% for B3.}\label{tab:abl}
\begin{tabular}{lccc}
\toprule
 & Trained & All demos & 1 demo/task \\
\midrule
M0 (RGB init, alignment) & enc. & 96.3 & 95.1 $\pm$ 0.6 \\
\quad random init & enc. & 88.0 & 73.4 $\pm$ 2.3 \\
\quad cosine term only & enc. & -- & 95.2 $\pm$ 0.6 \\
\quad norm.-MSE term only & enc. & -- & 94.7 $\pm$ 0.3 \\
\quad action loss (B3-enc) & enc. & -- & 90.5 \\
B3 (action loss) & all & 96.8 & 81.5 $\pm$ 2.9 \\
\quad 10$\times$ lower LR & all & -- & 87.0 $\pm$ 1.3$^\dagger$ \\
\bottomrule
\end{tabular}
\end{table}

\textbf{Starting weights and training objective.} The initial weights have a larger effect on success than the choice of loss term (Table~\ref{tab:abl}). With all demonstrations, starting from random weights instead of RGB weights lowers success from 96.3\% to 88.0\%, an 8.3-point drop (222 versus 57 discordant pairs, $p{=}3.6{\times}10^{-24}$). With one demonstration per task, the drop grows to 21.7 points, from $95.1\pm0.6$\% to $73.4\pm2.3$\% across five subsets (each $p{<}10^{-80}$). On Long, success falls from 92.2\% to 70.0\% with all demonstrations and from 88.7\% to 46.3\% with one per task.

Either loss term alone yields success within 1.1 points of the combined loss on matched subsets (all $p{\geq}0.07$). Cosine loss alone gives 95.4, 95.8 and 94.6\% on subsets 0--2. Normalized squared error alone gives 94.5 and 94.9\% on subsets 0 and 1.

\textbf{Alignment time.} Shortening the schedule from 30{,}000 to 3{,}000 steps gives 94.0\% on subset~0 in about 14 minutes on one GPU. This is 1.6 points below the full schedule (57 versus 89 discordant pairs, $p{=}0.01$). On subsets 1 and 2 the shorter schedule gives 92.8\% and 93.2\%, gaps of 1.6--2.1 points ($p{\le}0.02$). A 10{,}000-step schedule gives 94.5--95.0\% on subsets 0--2, within 0.6 points of the full schedule (each $p{\ge}0.39$).

\textbf{Tasks held out of alignment.} We align the encoder on tasks 0--4 of each suite and test all 40 tasks with clean depth and 50 trials per task. On the 20 tasks used for alignment, this encoder reaches 97.4\% versus 97.7\% for the encoder aligned on all tasks ($p{=}0.76$). On the 20 held-out tasks it reaches 92.7\%, 2.5 points below the all-task encoder (95.2\%, $p{=}0.015$).

\begin{table*}[t]\centering\caption{Success under changes to the scene or task (\%, paired trials). LIBERO-Plus uses one trial per case and LIBERO-PRO uses 50 per task. The $p$-values compare standard alignment (M0) with RGB (R). M0-NA adds noise during alignment. B3 and M1 start full-model fine-tuning from the RGB and aligned encoders, respectively.}\label{tab:robust}
\begin{tabular}{lccccccc}
\toprule
Perturbation & $n$ & R & M0 & $p$ & M0-NA & B3 & M1 \\
\midrule
LIBERO-Plus: Background Textures & 1076 & 94.6 & 93.9 & 0.42 & 93.4 & 95.8 & 94.8 \\
LIBERO-Plus: Light Conditions & 1142 & 95.5 & 94.1 & 0.11 & 94.6 & 95.9 & 94.5 \\
LIBERO-Plus: Objects Layout & 1525 & 85.2 & 85.5 & 0.79 & 86.1 & 85.8 & 84.9 \\
LIBERO-Plus: Camera Viewpoints & 1599 & 70.2 & 61.9 & $<10^{-4}$ & 60.5 & 63.4 & 60.6 \\
LIBERO-Plus: Language Instructions & 1537 & 85.7 & 84.4 & 0.12 & 84.2 & 83.7 & 83.7 \\
LIBERO-Plus: Robot Initial States & 1550 & 74.8 & 73.1 & 0.11 & 72.0 & 75.1 & 74.8 \\
LIBERO-PRO: object swap & 2000 & 25.5 & 25.9 & 0.63 & -- & -- & -- \\
LIBERO-PRO: object appearance & 2000 & 86.3 & 86.3 & 1 & -- & -- & -- \\
\bottomrule
\end{tabular}
\end{table*}

\textbf{Changes in viewpoint and scene.} Viewpoint changes give both policies their lowest success rates and produce the largest gap on LIBERO-Plus (Table~\ref{tab:robust}). The RGB policy succeeds in 70.2\% of trials and the aligned depth policy in 61.9\%, a difference of 8.3 points. In each of the other five families the gap is under two points. Depth scores lower on background textures, lighting, language instructions and initial robot states, and slightly higher on object layout. Adding noise during alignment changes success by less than two points in each family (all $p{\ge}0.24$).

Full-model fine-tuning also leaves a gap under viewpoint changes: the policies starting from the RGB and aligned encoders score 63.4\% and 60.6\%, respectively. Both trail RGB by two points on changed instructions ($p{=}0.02$). On viewpoint, instruction and initial-state changes, each comparison of the fine-tuned policies with alignment alone gives $p{\ge}0.07$.

On background, lighting and layout changes, full-model fine-tuning from RGB weights stays within 1.2 points of RGB in each family. Across these three families it achieves 91.8\%, compared with 91.1\% for RGB ($p{=}0.17$) and 90.5\% for alignment alone ($p{=}0.014$). Fine-tuning after alignment gives 90.7\% ($p{=}0.46$ versus RGB, $p{=}0.83$ versus alignment alone).

\textbf{Object appearance and identity.} On LIBERO-PRO, both the RGB and aligned depth policies score 86.3\% when object appearance changes. When one object replaces another, success falls to 25.5\% and 25.9\%, respectively. RGB conveys color and texture, whereas depth encodes geometry. The similar scores are consistent with prior observations that policies can repeat familiar grasping motions at learned locations even after an unrelated object replaces the target~\cite{zhou2025liberopro}.

\begin{figure*}[t]\centering\includegraphics[width=\textwidth]{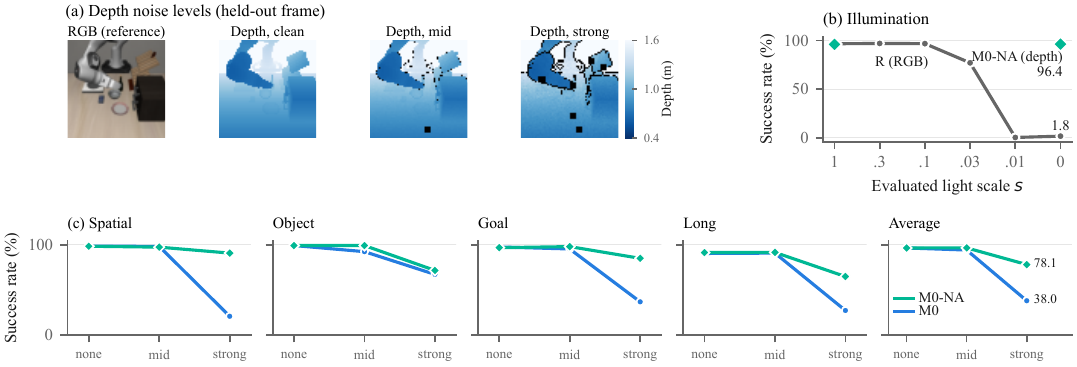}
\caption{Simulated sensor conditions. (a) A held-out front view from LIBERO-Goal, in RGB and at three depth noise levels. Depth uses a common color scale (0.4--1.6\,m); black marks invalid pixels. (b) Task success at each light level $s$ (equally spaced labels, 2{,}000 paired trials per point). The renderer computes depth independently of lighting. We evaluate the noise-trained encoder at $s{=}1$ and $s{=}0$. (c) Success with standard and noise-aware alignment, by suite (500 paired episodes per point) and across all four suites (2{,}000).}\label{fig:robust}\end{figure*}

\textbf{Sensor noise.} Under strong synthetic depth noise, adding noise during alignment raises success from 38.0\% to 78.1\% ($p{<}10^{-4}$; Fig.~\ref{fig:robust}c). On Spatial, success rises from 20.8\% to 90.8\%. The noise-trained policy reaches 85.0\% on Goal. Object shows the smallest gain, from 67.2\% to 71.6\%.

Both policies score 96.5\% on clean depth in this comparison. At the mid noise level, standard alignment gives 94.2\%, a drop of 2.3 points concentrated mainly in Object (92.4\%). Noise-aware alignment gives 96.6\% ($p{=}1.2{\times}10^{-4}$ versus standard alignment).

\begin{figure}[t]\centering\includegraphics[width=\columnwidth]{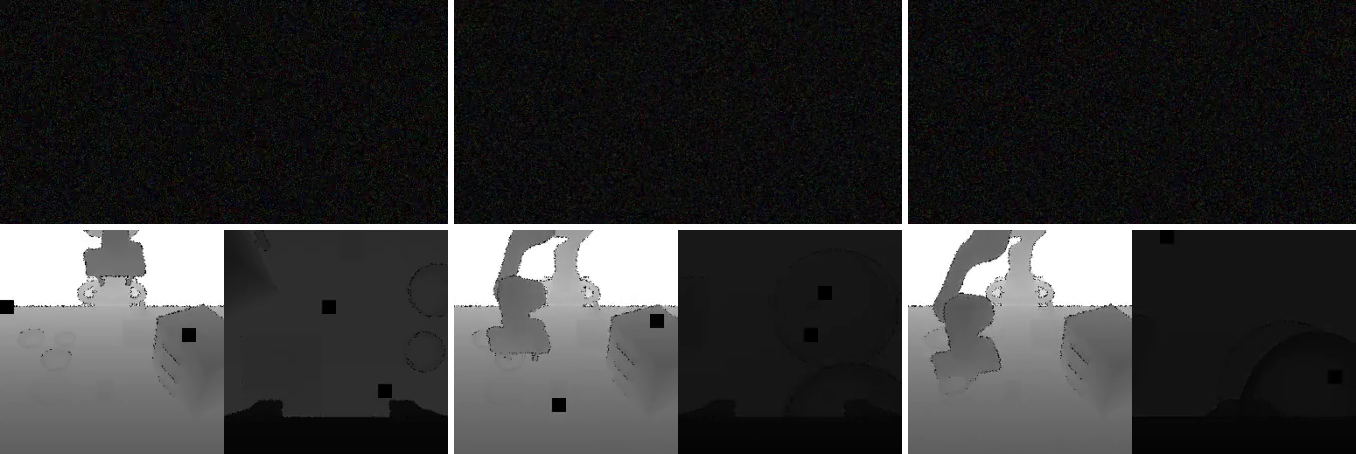}
\caption{Front and wrist views in simulated darkness (LIBERO-Spatial, task~0). Top: the RGB policy fails with automatic gain at $16\times$. Bottom: the depth policy completes the task with mid-level synthetic noise.}\label{fig:dark}\end{figure}

\textbf{Illumination.} The simulator varies the light reaching the RGB cameras independently of the rendered depth. With mid-level depth noise, the noise-trained policy succeeds in 96.2\% of trials in normal light and 96.4\% in darkness (Figs.~\ref{fig:robust}b and~\ref{fig:dark}). RGB success falls from 96.7\% to 1.8\%. In darkness the depth and RGB policies complete 1{,}928 and 35 of the same 2{,}000 trials, respectively ($p{<}10^{-4}$). All 35 RGB successes occur on one Goal task, \emph{turn on the stove} (35 of 50 trials), suggesting that this task sometimes requires little visual information.

At light scales $s{=}0.3$ and $0.1$, RGB success is 97.1\% and 96.9\%, respectively. At $s{=}0.03$ the camera still captures a dim scene and success is 77.1\%. At $s{=}0.01$ automatic gain produces a visible but noisy image and the policy completes 8 of 2{,}000 trials (0.4\%).

\begin{table}[t]\centering\caption{Exchanging the initial locations of two objects in LIBERO-Object (success \%, 500 episodes per cell). Near and far refer to the most and least similar shapes by Chamfer distance~\cite{fan2017point}. Standard positions: R and B3 from Table~\ref{tab:main}, M0-NA from Fig.~\ref{fig:robust}c (clean depth), and B5 from its LIBERO evaluation.}\label{tab:swap}
\begin{tabular}{lcccc}
\toprule
Swap partner & R & M0-NA & B3 & B5 \\
\midrule
none (standard) & 98.6 & 99.2 & 99.6 & 92.6 \\
near (most similar) & 3.4 & 0.0 & 0.0 & 0.0 \\
far (least similar) & 13.8 & 9.2 & 12.2 & 0.0 \\
\bottomrule
\end{tabular}
\end{table}

\textbf{Target position.} We exchange the starting positions of the target and either the most or the least similar object in LIBERO-Object (Table~\ref{tab:swap}). We measure shape similarity by symmetric Chamfer distance. After centering and aligning the meshes in yaw, we sample 3{,}000 surface points per mesh at simulation scale and average nearest-point distances in both directions. We use unsquared distances in millimeters, adapting the measure in~\cite{fan2017point}.

The RGB policy succeeds in 98.6\% of trials at the standard positions, 3.4\% after a swap with the most similar object and 13.8\% after a swap with the least similar object. Across all four policies, including the point-cloud policy trained from scratch, success after a swap ranges from 0 to 13.8\%. These results are consistent with reliance on familiar target locations.

\section{Scope of Validation}
The simulator supplies paired RGB and depth images of the same scene. Our noise model captures four features of active stereo sensing: range-dependent noise, missing readings at edges, missing patches and a minimum sensing distance~\cite{keselman2017realsense,ahn2019d435}. Physical sensors also encounter surface effects on dark, transparent or reflective materials, interference from sunlight and multiple reflections~\cite{keselman2017realsense,intel2019d400}. These effects lie outside the simulation.

On LIBERO each target starts within a region of about $5\times5$\,cm. Moving the LIBERO-Object target by about 10\,cm in LIBERO-Plus reduces success to 58\% for both RGB and aligned depth. In the position-swap experiment, all four policies succeed in at most 13.8\% of trials (Table~\ref{tab:swap}). Together with the LIBERO-Plus and LIBERO-PRO results~\cite{fei2025liberoplus,zhou2025liberopro}, these observations point to the importance of familiar layouts.

Some LIBERO-Object targets sit beside objects of almost the same shape, such as two cans of the same size. Their meshes differ by less than 2\,mm in symmetric Chamfer distance. The depth policies perform much like RGB in these familiar layouts. Selecting a red cup among cups of the same shape poses a different problem: the instruction requires a color cue that depth alone cannot provide~\cite{watanabe2026lights}.

\section{Conclusion}
The adapted $\pi_{0.5}$ policy performs familiar simulated tasks using depth as its only visual input. Matching the original encoder's patch tokens with paired images lets the policy keep its language model and action generator fixed. Even with images from one demonstration per task, the adapted policy succeeds in 95.1\% of LIBERO trials on average across five subsets.

Token agreement tracks task success more closely across all encoders than among those initialized from RGB weights. Training with noisy depth images improves performance under strong synthetic noise while preserving performance on clean depth. Changes in camera viewpoint produce the largest gap between depth and RGB on LIBERO-Plus. Both policies complete far fewer tasks when objects exchange positions.

\section*{Acknowledgment}
This work was supported by the Korea Institute of Industrial Technology (KITECH) under Grant No. EH-26-0002.

\noindent\textit{Use of AI tools.} The authors used OpenAI Codex and Anthropic Claude to help revise and review the manuscript.
\bibliographystyle{IEEEtran}
\bibliography{refs}
\end{document}